\documentclass[letterpaper]{article}
\usepackage{spconf,graphicx}

\usepackage{cite}
\usepackage{amsmath,amssymb,amsfonts}
\usepackage{textcomp}
\usepackage{xcolor}
\usepackage{makecell}
\usepackage{url}
\usepackage{hyperref}
\DeclareUnicodeCharacter{2011}{\mbox{-}}
\DeclareUnicodeCharacter{2191}{\ensuremath{\uparrow}}
\DeclareUnicodeCharacter{2193}{\ensuremath{\downarrow}}

\def\BibTeX{{\rm B\kern-.05em{\sc i\kern-.025em b}\kern-.08em
    T\kern-.1667em\lower.7ex\hbox{E}\kern-.125emX}}
\begin{document}
\ninept

\title{A Comprehensive Benchmark for Evaluating Video Colorization and Color Propagation Methods}

\name{Sergey Muravlev$^{1}$ \qquad Sergey Lavrushkin$^{2}$ \qquad David Chikovani$^{1}$ \qquad Dmitriy Vatolin$^{2,1}$}

\address{
    $^{1}$Lomonosov Moscow State University, Moscow, Russian Federation \\
    $^{2}$MSU Institute for Artificial Intelligence, Moscow, Russian Federation \\
    \{sergey.muravlev, sergey.lavrushkin, david.chikovani, dmitriy\}@graphics.cs.msu.ru
}

\addtolength{\footskip}{20pt}
\copyrightnotice{%
  \parbox[b]{\textwidth}{\footnotesize\raggedright
    \copyright\ 2026 IEEE. Personal use of this material is permitted.
    Permission from IEEE must be obtained for all other uses, in any current
    or future media, including reprinting/republishing this material for
    advertising or promotional purposes, creating new collective works,
    for resale or redistribution to servers or lists, or reuse of any
    copyrighted component of this work in other works.\\
    Published in the \emph{2026 IEEE International Conference on Acoustics,
    Speech and Signal Processing (ICASSP)}, pp.~8562--8566.
    \mbox{DOI: \href{https://doi.org/10.1109/ICASSP55912.2026.11461527}%
      {10.1109/ICASSP55912.2026.11461527}.}%
  }%
}
\maketitle
\thispagestyle{preprint}

\begin{abstract}
Video colorization and color propagation transform grayscale footage into a realistic color version. The field lacks a standardized evaluation framework to compare algorithms under diverse conditions. In this paper, we present the first comprehensive benchmark for video colorization, providing a rigorous comparison of 13 exemplar-based and fully automatic colorization methods. We introduce new  datasets consisting of 153 diverse real-world scenes with annotated subjective quality scores. We also propose a novel evaluation metric, the Video Colorization Quality Index (VCQI), which is trained on human ratings and outperforms existing objective metrics in predicting perceived video colorization quality. Extensive experiments on this benchmark highlight the relative strengths and weaknesses of current colorization methods.
\end{abstract}

\begin{keywords}
colorization, color propagation, video processing, quality assessment
\end{keywords}
\section{Introduction}
Colorization is the process of converting grayscale images or videos into visually realistic color versions. This task has significant practical value in revitalizing historical monochrome footage and enabling creative recoloring in modern media production. Manual, handcrafted colorization is very labor‑intensive and time consuming, underscoring the demand for robust automatic methods. While the emergence of deep learning has made automated image colorization increasingly feasible, video colorization remains especially challenging due to the need for maintaining temporal consistency across consecutive frames.

Video colorization is fundamentally an ill-posed, multi-modal problem due to its intrinsic ambiguity. While some objects have a single, well-defined color in the real world, many others—such as human skin, clothing, or the sky—can exhibit a wide range of plausible colorations. This ambiguity, coupled with the requirement to maintain temporal consistency and prevent flickering or color shifts across consecutive frames, makes the task of video colorization particularly challenging.

In prior work on video colorization, evaluation has largely relied on standard objective metrics to quantify reconstruction accuracy. However, these measures were never validated against human judgments in the task of colorization, nor do they address perceptually important artifacts like unnatural color bleeding, washout, or temporal flicker. Additionally, most comparisons have used datasets originally collected for other tasks not related to video colorization. As a result, scenes can contain sudden object appearances or complex motions not covered by the initial color reference frame—making objective scores potentially misleading under these excessively challenging conditions. This gap motivates the creation of a comprehensive benchmark, including a specialized video colorization dataset and a new metric that incorporates subjective human judgments to more accurately reflect the visual quality experienced by real viewers.
\begin{figure}[!tb]
  \includegraphics[width=\linewidth]{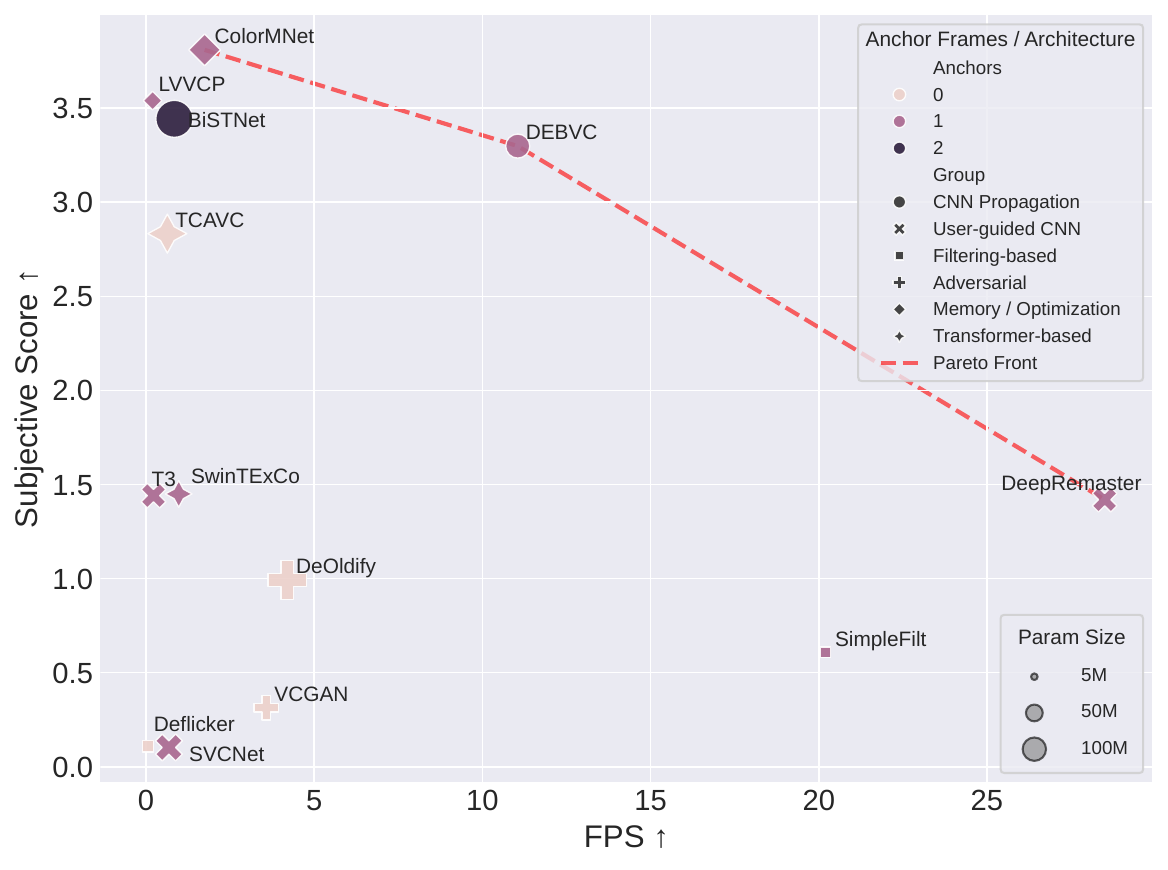}
  \vspace{-8mm}
  \caption{Subjective evaluation results for video colorization methods. ColorMNet, DEBVC, and DeepRemaster lie on the Pareto-optimal frontier, demonstrating a favorable trade-off between perceptual quality and computational speed.}
  \label{fig:subj}
  \vspace{-6mm}
\end{figure}

In this paper, we present the first comprehensive benchmark for evaluating video colorization techniques. First, we introduce a new dataset specifically curated for benchmarking video colorization, which includes a diverse collection of video sequences representative of various content types. Second, we assess state-of-the-art colorization and color propagation methods, offering objective comparisons of their performance. Third, we propose a novel evaluation metric—the Video Colorization Quality Index (VCQI) --- which demonstrates a strong correlation with human subjective assessments.

Detailed comparative results, along with the proposed dataset, are available on \href{https://videoprocessing.ai/benchmarks/video-colorization.html}{the benchmark webpage}.



 \section{Related Work}

Early color propagation methods relied on user-drawn scribbles~\cite{levin2004colorization} to guide color assignment in grayscale images. While this approach could yield impressive results, it required considerable user input and precise manual color selection. Exemplar-based methods later emerged~\cite{welsh2002transferring, irony2005colorization}, transferring color from a reference image to a target grayscale frame, though their effectiveness depended heavily on the exemplar’s quality and relevance. Subsequently, fully automatic techniques were developed~\cite{iizuka2016let, zhang2016colorful}, leveraging convolutional neural networks (CNNs) to process grayscale images, enabling plausible colorizations without external input. More recent models~\cite{Zhang2019DEBVC, meyer2018deep} extended these ideas to full videos by learning spatio-temporal representations that support data-driven color propagation across frames. Modern video colorization methods~--- both fully automatic and exemplar-based~--- employ CNN encoders, recurrent propagation, attention mechanisms, generative adversarial networks (GANs), and memory-augmented feature-propagation frameworks (see Table \ref{tab:color_methods}).

\begin{table}[b]
\vspace{-6mm}
\caption{Architectural overview of benchmarked video colorization methods.}
\vspace{-4mm}
\begin{center}
\small
\resizebox{\linewidth}{!}{
\begin{tabular}{|l|l|c|}
\hline
\textbf{Method} & \textbf{Architecture Summary} & \makecell{\textbf{Anchor} \\
\textbf{Frames}} \\
\hline
BiSTNet~\cite{Yang2022BiSTNet}       & Bidirectional CNN with exemplar matching            & 2 \\
DEBVC~\cite{Zhang2019DEBVC}           & CNN with correspondence and recurrent modules       & 1 \\
DeepRemaster~\cite{Iizuka2019DeepRemaster}  & CNN with temporal and attention modules             & 1 \\
Deflicker~\cite{Lei2023Deflicker}     & Implicit coordinate MLP and neural filtering        & 0 \\
DeOldify~\cite{Salmona2022DeOldify}              & U-Net generator with adversarial refinement                    & 0 \\
LVVCP~\cite{Hofinger2022LVVCP}           & CNN with motion and semantic-based propagation      & 1 \\
SimpleFilt (baseline)                     & Separable filters for color propagation           & 1 \\
SVCNet~\cite{Zhao2023SVCNet}          & Scribble-based CNN with temporal smoothing          & 1 \\
T3~\cite{Zhao2023T3}                 & CNN with test-time tuning for exemplar adaptation   & 1 \\
TCAVC~\cite{Zhang2023TCAVC}           & Automatic CNN with semantic propagation             & 0 \\
VCGAN~\cite{Zhao2022VCGAN}            & GAN with recurrent and semantic modules             & 0 \\
ColorMNet~\cite{Yang2024ColorMNet}     & CNN with memory-based feature propagation           & 1 \\
SwinTExCo~\cite{Tran2025SwinTExCo}        & Swin Transformer with exemplar attention            & 1 \\
\hline
\end{tabular}
}
\label{tab:color_methods}
\end{center}
\vspace{-6mm}
\end{table}

\begin{table}[t]
\caption{Comparison of datasets used for video colorization evaluation.}
\vspace{-6mm}
\begin{center}
\small
\resizebox{\linewidth}{!}{
\begin{tabular}{|l|c|c|c|c|}
\hline
\textbf{Dataset} & \makecell{\textbf{Clips}} & \makecell{\textbf{Avg. Frames} \\ \textbf{per Clip}} & \textbf{Resolution} & \textbf{SI Range} \\
\hline
Davis~\cite{ponttuset20182017davischallengevideo}               & 30  & 70  & 1920×1080   & (0.016, 0.083) \\
Videvo~\cite{videvo}             & 35  & 100 & 1920×1080   & (0.039, 0.077) \\
NTIRE2023 ~\cite{ntire}         & 15  & 289 & 960×536     & (0.043, 0.102) \\
Full Resolution (ours)   & 36  & 73  & 1920×1080   & (0.023, 0.118) \\
Spatial Crops (ours)       & 42  & 75  & 400×400     & (0.027, 0.122) \\
Training (ours)       & 75  & 68  & 1920×1080   & (0.013, 0.119) \\
\hline
\end{tabular}
}
\label{tab:video_datasets}
\end{center}
\vspace{-6mm}
\end{table}

Most datasets used for video colorization evaluation typically reuse general-purpose video collections. For example, the DAVIS dataset~\cite{ponttuset20182017davischallengevideo} comprises 30 full-HD clips originally collected for video object segmentation. The Videvo dataset~\cite{videvo} is built from free stock footage, also at 1920$\times$1080, but features longer sequences and a wide variety of scenes. The NTIRE2023 video colorization challenge ~\cite{ntire} uses clips from the Large-scale Diverse Video (LDV) dataset, which contains diverse content categories, a range of motion types, and varying frame rates. While these datasets are valuable for general video-analysis tasks, they were not designed specifically for color propagation~--- clips may contain objects that enter or leave the frame between the first and last frames, resulting in an unfair evaluation of color propagation algorithms.
\begin{figure*}[!t]
  \vspace{-10mm}
  \includegraphics[width=\textwidth]{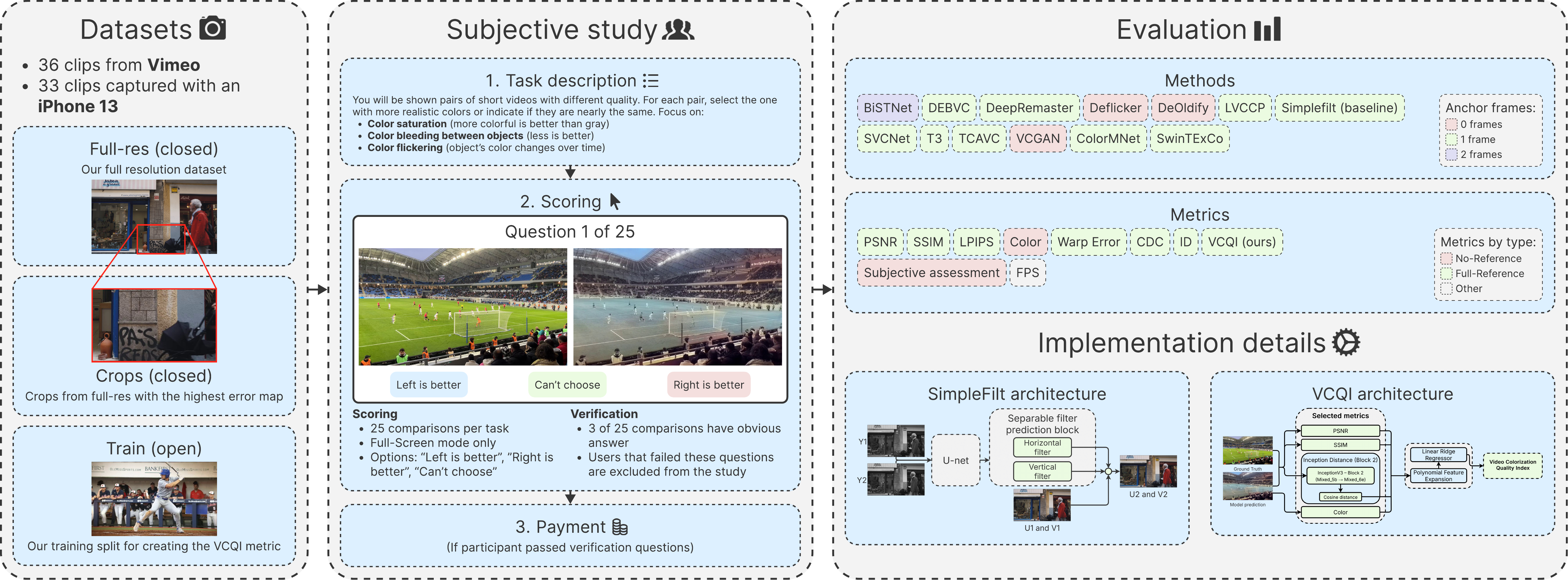}
  \caption{Visualization of the benchmark pipeline, including dataset collection, subjective assessment, and evaluation stages.}
  \label{fig:benchmark-pipeline}
  \vspace{-6mm}
\end{figure*}
\section{Methodology}
\subsection{Dataset}
To enable accurate and robust comparison of video colorization methods, we introduce a new dataset specifically designed for this task. The source material comprises 36 copyright-free clips obtained from the Vimeo platform (Creative Commons CC0 licence) and additional footage captured with an iPhone 13. 

Evaluations were conducted on both the original full-resolution videos and spatial crops. This dual approach allowed us to investigate how resolution affects the perceptual quality of colorized videos and whether localized artifacts influence the methods’ performance. Crops concentrate on the regions where colorization artifacts are most likely to occur. Specifically, we first obtain per-pixel mean-squared-error maps by averaging the errors of several representative colorization models with respect to ground-truth chrominance. The axis-aligned window that maximizes the mean error is then extracted; some sequences yield multiple non-overlapping windows, resulting in 42 crops in total.  

To support the development of our video colorization quality metric, we also constructed a training dataset consisting of 75 grayscale video sequences collected from Vimeo and an iPhone 13 camera, each paired with their colorized first and last anchor frames and accompanied by human subjective evaluations. This dataset is publicly available to promote further research and facilitate standardized benchmarking within the field.
Table \ref{tab:video_datasets} presents a comparative analysis of our datasets and those commonly used in video colorization research. To quantify the diversity of video content, we examine the range of spatial information (\textit{SI}) computed using the implementation from VQMT~\cite{vqmt} over luminance frames; a wider \textit{SI} span indicates greater variation in scene complexity. Our dataset exhibits the broadest \textit{SI} range among all benchmarks considered, reflecting higher content diversity. By design, the average clip length is shorter than in previous datasets: each clip is trimmed so that no new object enters or exits the field of view between the first and last frames, a property crucial for fair evaluation of color propagation algorithms that assume temporal object permanence.
\vspace{-2mm}
\subsection{Evaluated methods}
To ensure an accurate and fair comparison, our benchmark evaluates thirteen video colorization methods that represent a diverse set of architectural paradigms. Table~\ref{tab:color_methods} summarizes the key characteristics of each method, including their architectural design and the number of anchor frames required during inference. The selected methods span both fully automatic and exemplar-based approaches and encompass a wide range of techniques, such as CNN-based encoders, recurrent propagation modules, attention mechanisms, GANs, and memory-augmented feature propagation frameworks. For clarity of analysis, these methods are further organized into architecture-based groups, which are visually encoded in Figure~\ref{fig:subj}.


To establish a baseline and filter out poorly performing methods, we trained SimpleFilt, a convolutional encoder–decoder that predicts separable filters for color propagation between consecutive frames. Following prior work in video frame interpolation~\cite{niklaus2017video}, the network predicts a separable filter for the source frame and convolves the source’s color channels with that filter to produce a colorized version of the target grayscale frame. SimpleFilt reliably propagates color under small inter-frame motion but exhibits color bleeding for larger motion. This is an intentional design choice used to expose the learned metric to realistic artifacts during training. The complete SimpleFilt architecture is illustrated in Figure ~\ref{fig:benchmark-pipeline}.

\subsection{Metrics}

To objectively assess video colorization quality, we utilize eight established evaluation metrics and introduce a novel machine-learning-based metric tailored for this task. The selected quality assessment methods are as follows.

\textbf{PSNR} (Peak Signal-to-Noise Ratio) and \textbf{SSIM} (Structural Similarity Index Measure)~\cite{wang2004image} are widely used for evaluating image and video reconstruction quality. In our benchmark, both metrics are computed on the A and B channels of the LAB color space to isolate chrominance differences and exclude luminance-related variations.

\textbf{LPIPS} (Learned Perceptual Image Patch Similarity)~\cite{lpips} quantifies perceptual similarity by comparing deep feature representations extracted from convolutional neural networks. It captures human visual perception more effectively than traditional pixel-wise metrics.

\textbf{Color}~\cite{color} is a no-reference metric that assesses the overall colorfulness of an image, based on the standard deviation of the A and B channels in LAB color space.

\textbf{Warp Error}~\cite{cdc} evaluates temporal stability by warping one frame to the next using optical flow and measuring the difference between the original and warped frames. Like other metrics, we compute it on the chrominance channels (A, B) to focus on color consistency.

\textbf{CDC} (Color Distribution Consistency)~\cite{cdc} measures the Jensen–Shannon divergence between the color distributions of consecutive frames. Unlike warping-based approaches, CDC is specifically designed for evaluating temporal consistency in video colorization and better captures flickering artifacts.
\begin{table}[!b]
\vspace{-6mm}
\centering
\caption{Objective metrics comparison in terms of correlation with the subjective scores on the full-res dataset.}
\resizebox{\linewidth}{!}{
\begin{tabular}{|l|c|c|c|c|c|c|c|c|}
\hline
\textbf{Correlation} & \textbf{PSNR} & \textbf{SSIM} & \textbf{LPIPS} & \textbf{Color} & \textbf{Inc Dist} & \textbf{CDC} & \textbf{WE} & \textbf{VCQI (ours)} \\
\hline
Pearson & 0.84401 & 0.77300 & 0.80718 & 0.66552 & 0.86495 & 0.20381 & 0.25083 & \textbf{0.91636} \\
Spearman & 0.82463 & 0.83257 & 0.83410 & 0.67659 & 0.87775 & 0.18697 & 0.35516 & \textbf{0.88584} \\
Kendall & 0.66239 & 0.66667 & 0.66382 & 0.54772 & 0.72650 & 0.14174 & 0.23647 & \textbf{0.74074} \\
\hline
\end{tabular}
}
\label{tab:correlation}
\end{table}
\textbf{ID} (Inception distance)~\cite{fid} evaluates perceptual similarity between images by computing the cosine distance between their feature representations extracted from the Inception v3 model. 

To better approximate human judgements, we introduce the \textbf{Video Colorization Quality Index (VCQI)}~--- a linear ridge-regression model trained on our subjective-rating training set. Using objective metrics as predictor variables, we exhaustively evaluated all metric subsets and selected the combination that maximized correlation with subjective ratings: PSNR, SSIM, Color, and ID. Because ID exhibited the strongest correlation with subjective ratings, we evaluated block-wise variants of ID across four InceptionV3 blocks. For each block we extract feature vectors for predicted and ground-truth images and compute the cosine distance between paired vectors. Per-frame distances are averaged across frames to produce a clip-level score. Features from Block 2 achieved the highest agreement with human evaluations and outperformed the original ID, indicating that Block 2’s intermediate, more abstract representations better capture the perceptual differences relevant to video colorization. 

To capture non-linear interactions among predictors, each metric was expanded into a third-order polynomial feature space, standardized, and then used to fit a ridge regression. The regularization strength was selected by sweeping a logarithmic grid to maximize Pearson correlation. The final VCQI is therefore a linear model in an enriched feature space whose learned coefficients weight individual metrics and their higher-order interactions, yielding closer agreement with human judgments than any single objective measure alone. The complete VCQI architecture is shown in Figure~\ref{fig:benchmark-pipeline}.
\begin{table*}[t]
\vspace{-10mm}
\caption{Comparison of video colorization methods on the proposed benchmark}
\begin{center}
\resizebox{\textwidth}{!}{
\begin{tabular}{|l|c|c|c|c|c|c|c|c|c||c|c|c|c|c|c|c|c|c|} 
\hline
\textbf{Dataset}       & \multicolumn{9}{c||}{\textbf{Full Resolution}}                                                                                                                              & \multicolumn{9}{c|}{\textbf{Spatial Crops}}                                                                                                                                  \\ 
\hline
\textbf{Model}         & \textbf{PSNR↑}    & \textbf{SSIM↑}   & \textbf{LPIPS↓}  & \textbf{Color↑}    & \textbf{ID↓}     & \textbf{CDC↓}    & \textbf{WE↓}     & \textbf{Subj↑}   & \textbf{VCQI↑}   & \textbf{PSNR↑}    & \textbf{SSIM↑}   & \textbf{LPIPS↓}  & \textbf{Color↑}    & \textbf{ID↓}     & \textbf{CDC↓}    & \textbf{WE↓}     & \textbf{Subj↑}   & \textbf{VCQI↑}    \\ 
\hline
ColorMNet†~ & 36.79052 & 0.89097 & 0.04639 & 160.51670 & \textbf{0.01314} & 0.00147 & 0.00113 & \textbf{3.81278} & 4.16114 & 34.33480 & 0.84564 & 0.05736 & 162.15128 & \textbf{0.02855} & 0.00348 & 0.00417 & \textbf{4.24211} & 3.72352 \\
LVVCP†~ & \textbf{37.91350} & \textbf{0.89338} & \textbf{0.04435} & 162.71129 & 0.01480 & 0.00049 & 0.00078 & 3.53997 & \textbf{4.26000} & \textbf{34.62802} & \textbf{0.84942} & \textbf{0.05431} & 159.91858 & 0.02958 & \textbf{0.00194} & 0.00379 & 3.13256 & \textbf{3.73189} \\
BiSTNet‡~ & 33.00772 & 0.83391 & 0.06232 & 169.26236 & 0.02633 & 0.00066 & 0.00085 & 3.44351 & 3.64876 & 31.99038 & 0.79857 & 0.06928 & 150.08618 & 0.04363 & 0.00260 & 0.00392 & 3.12800 & 3.24056 \\
DEBVC†~ & 31.90667 & 0.81580 & 0.08164 & \textbf{197.21869} & 0.03254 & 0.00085 & 0.00103 & 3.29869 & 3.51172 & 30.60747 & 0.77116 & 0.08579 & \textbf{171.00234} & 0.05287 & 0.00294 & 0.00482 & 2.72191 & 3.07830 \\
TCAVC†~ & 34.24360 & 0.84858 & 0.06173 & 137.89073 & 0.02548 & 0.00042 & 0.00128 & 2.83342 & 3.61439 & 32.06249 & 0.80652 & 0.07118 & 127.55386 & 0.04641 & 0.00219 & 0.00575 & 2.48944 & 3.13489 \\
SwinTExCo†~ & 28.92646 & 0.70924 & 0.10928 & 122.05089 & 0.07372 & 0.00106 & 0.00095 & 1.44849 & 2.46246 & 27.56657 & 0.65771 & 0.12712 & 86.04111 & 0.08931 & 0.00306 & 0.00371 & 1.40344 & 2.11682 \\
T3†~ & 30.85570 & 0.79002 & 0.09151 & 100.15393 & 0.06373 & 0.00240 & 0.00107 & 1.44092 & 2.72175 & 28.77235 & 0.72493 & 0.10969 & 82.17822 & 0.08918 & 0.00527 & 0.00403 & 1.28509 & 2.21421 \\
DeepRemaster†~ & 30.84050 & 0.76852 & 0.10475 & 99.29209 & 0.06583 & 0.00256 & 0.00094 & 1.41948 & 2.65489 & 28.78703 & 0.71200 & 0.11797 & 81.96449 & 0.09383 & 0.00430 & 0.00356 & 1.29661 & 2.15267 \\
DeOldify*~ & 23.38472 & 0.31254 & 0.21323 & 47.79030 & 0.08745 & 0.00097 & 0.00159 & 0.99212 & 1.70163 & 23.11469 & 0.33974 & 0.19906 & 49.75920 & 0.09827 & 0.00327 & 0.00577 & 1.06450 & 1.65805 \\
SimpleFilt (baseline)† & 29.96598 & 0.72829 & 0.11085 & 135.09565 & 0.08221 & 0.00047 & 0.00079 & 0.60834 & 2.42446 & 27.03663 & 0.62839 & 0.14305 & 114.07064 & 0.10716 & 0.00220 & 0.00344 & 0.52055 & 1.90705 \\
VCGAN*~ & 23.40353 & 0.33554 & 0.20539 & 35.61481 & 0.11552 & 0.00187 & 0.00068 & 0.31270 & 1.54142 & 23.58048 & 0.35094 & 0.19991 & 21.88014 & 0.11897 & 0.00356 & \textbf{0.00224} & 0.69354 & 1.51956 \\
Deflicker*~ & 22.80993 & 0.29197 & 0.24588 & 91.11654 & 0.15136 & \textbf{0.00022} & \textbf{0.00055} & 0.10911 & 1.35352 & 22.63385 & 0.28463 & 0.27487 & 59.29405 & 0.16790 & 0.00199 & 0.00244 & 0.09246 & 1.30838 \\
SVCNet†~ & 23.49794 & 0.31695 & 0.19454 & 47.48420 & 0.09786 & 0.00084 & 0.00077 & 0.10222 & 1.62896 & 23.30799 & 0.30234 & 0.20094 & 45.01390 & 0.11070 & 0.00434 & 0.00351 & 0.51052 & 1.51928 \\
\hline
\end{tabular}
\label{tab:method_comparison}}
\end{center}
\vspace{0mm}
\parbox{0.95\textwidth}{\footnotesize † indicates color propagation using 1 anchor frame; ‡ indicates color propagation using 2 anchor frames; * denotes fully automatic colorization methods. The table is sorted according to subjective evaluation results on the full-resolution dataset.}
\end{table*}

\begin{figure*}[!t]
  \includegraphics[width=\textwidth]{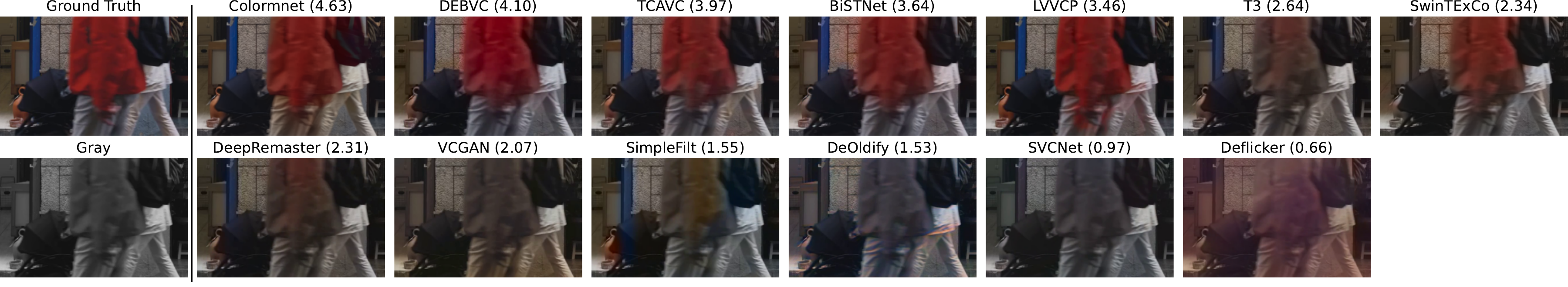}
  \vspace{-8mm}
  \caption{Visualization of video colorization methods on the spatial crops dataset with their subjective scores.}
  \label{fig:methods_vis}
  \vspace{-6mm}
\end{figure*}

\subsection{Subjective study}
To obtain a reliable subjective evaluation of video colorization methods, we conducted a large-scale crowdsourced study on the Subjectify.us platform, involving over 4,000 participants. The assessment was performed across three dataset configurations: full-resolution videos, spatial crops, and the training dataset. In each trial, participants were presented with a pair of video clips and asked to select the one they found more visually appealing. The evaluation criteria included color saturation, the presence of unrealistic color bleeding, color washout, and flickering artifacts. Although the clips were shown one at a time, users could freely switch between them by pressing a button~--- an interaction design that facilitates the detection of subtle perceptual differences between colorization methods.

To ensure reliability, each video pair was evaluated by a minimum of 10 independent participants. Each participant was shown 22 pairs of videos from which he had
to choose which of them had greater visual quality. Additionally, three verification questions with obvious answers were embedded in the study to identify and exclude low-quality or inattentive responses. Each participant could complete the comparison only once and comparisons were allowed only in full-screen mode.

The results of the pairwise comparisons were aggregated into final subjective scores using the Bradley–Terry probability model, which estimates a relative ranking of all evaluated methods based on their comparative performance, providing both per-clip and overall dataset scores.
The full subjective study pipeline is shown in Figure~\ref{fig:benchmark-pipeline}.


\section{Results}

\subsection{Metrics correlation}
Table \ref{tab:correlation} provides a detailed analysis of the correlation between objective quality metrics and the subjective scores obtained from human evaluations. Among the compared metrics, VCQI demonstrates the strongest correlation with subjective scores, suggesting its superior alignment with human perception of video colorization quality.

To better understand the contribution of the regression model used in VCQI, we conducted an ablation study comparing different regression architectures (Table~\ref{tab:model_ablation}). All models were trained on the optimal combination of metrics (PSNR, SSIM, Color, and ID Block 2). The results indicate that Ridge regression achieves the strongest and most consistent correlation with subjective scores. This behavior is expected given the limited size of the training dataset, as more expressive models tend to overfit and exhibit reduced generalization performance under data scarcity.

Additionally, standard full-reference metrics (both statistical and learned) exhibit relatively high correlation with human ratings, while several metrics specialized for the task of colorization~--- such as CDC and WE~--- show weaker correlation, indicating limited effectiveness in capturing perceptual quality.

\subsection{Methods comparison}
Benchmark results (Table \ref{tab:method_comparison}) demonstrate that exemplar-based methods consistently outperform fully automatic approaches, underscoring the critical importance of anchor frames for accurate color prediction. In particular, approaches that integrate memory-based spatio-temporal feature propagation (ColorMNet) and variational semantic propagation guided by motion (LVVCP) achieve the highest performance. GAN-based and filtering-based methods (DeOldify, VCGAN, SVCNet, and Deflicker) perform below our baseline and are effectively unsuitable for robust video colorization. Figure~\ref{fig:methods_vis} illustrates the qualitative differences between methods on a particularly challenging crop containing a moving object, highlighting how top-performing models preserve spatial and temporal coherence more effectively than lower-ranked approaches, in line with our quantitative findings.

To illustrate the trade-off between method quality and processing speed, we evaluated each model’s subjective score against its FPS throughput; the results are shown in Figure \ref{fig:subj}. Architectural groups are indicated by marker shape, while marker size reflects model parameter count. ColorMNet, DEBVC, and DeepRemaster demonstrate a balanced compromise between visual quality and computational speed. Model size alone does not directly correlate with performance, as several high-capacity models exhibit lower subjective scores than more compact architectures, indicating that architectural choices are more critical than parameter count.

Using two anchor frames for color propagation, as in BiSTNet, does not show improved performance in our experiments~--- this method consistently underperforms compared to the best single-anchor approaches across all evaluation metrics. These findings suggest that two anchor strategies are still insufficiently explored and represent a promising direction for further research.

Moreover, we evaluated the representativeness of spatial crops by computing PLCC between subjective rankings on full-resolution videos and their cropped versions. The resulting PLCC of 0.99 confirms that performance assessments based on spatial crops closely mirror those on full-resolution dataset. This strong relation validates that spatial crops can be used for efficient and reliable benchmarking of video colorization methods.
\vspace{-2.5mm}
\section{Conclusion}
This work presents the first unified benchmark for video colorization, analyzing thirteen diverse methods using a purpose-built dataset. Our VCQI metric demonstrates superior alignment with human perception, surpassing existing objective measures in predicting visual quality. By releasing these tools, we aim to facilitate progress in perceptual accuracy of video colorization. This benchmark fosters reproducibility and objective comparison, serving as a catalyst for the development of more temporally consistent and visually compelling video colorization algorithms.

\section{Acknowledgments}
The research was carried out using the MSU-270 supercomputer of Lomonosov Moscow State University.
\vspace{-3mm}

\begin{table}[!b]
\vspace{-6mm}
\centering
\caption{Ablation study of regression model architectures in terms of correlation with subjective scores on the full-res dataset.}
\resizebox{\linewidth}{!}{
\begin{tabular}{|l|c|c|c|c|}
\hline
\textbf{Correlation} & \textbf{Random Forest} & \textbf{Ridge} & \textbf{Boosting} & \textbf{Neural Network} \\
\hline
Pearson   & 0.88854 & \textbf{0.91636} & 0.88736 & 0.78496 \\
Spearman  & 0.84539 & \textbf{0.88584} & 0.85671 & 0.72756 \\
Kendall   & 0.67450 & \textbf{0.74074} & 0.70086 & 0.57193 \\
\hline
\end{tabular}
}
\label{tab:model_ablation}
\end{table}

\clearpage
\section{Compliance with Ethical Standards}
This work reports computational results on evaluation of perceptual quality of video colorization methods. Human participants were only involved through crowdsourcing on the Subjectify.us platform for subjective quality assessment, which does not require formal ethical approval.
\let\OLDthebibliography\thebibliography
\let\ENDOLDthebibliography\endthebibliography
\renewenvironment{thebibliography}[1]{
  \OLDthebibliography{#1}
  \setlength{\parskip}{0pt}   
  \setlength{\itemsep}{0pt}   
}{\ENDOLDthebibliography}
\vspace{-6mm}
\bibliographystyle{IEEEbib}
\bibliography{main}
\end{document}